\documentclass[11pt]{article}
\newcommand{\PaperAuthors}{Vasileios Sevetlidis\footnote{Corresponding author: vasiseve@athenarc.gr}, Vasileios Arampatzakis, George Pavlidis}
\newcommand*{\PaperAffiliation}{Athena Research Center}
\usepackage[letterpaper,margin=1in,headheight=15pt]{geometry}
\usepackage{amsmath,amssymb,amsthm,booktabs,xcolor,fancyhdr,hyperref}
\definecolor{ink}{HTML}{15334A}
\definecolor{sea}{HTML}{006862}
\hypersetup{colorlinks=true,urlcolor=sea,linkcolor=sea,citecolor=sea,pdftitle={The Value of Adaptive Follow-Up in Learning from Selectively Verified Labels},pdfauthor={\PaperAuthors}}
\newcommand{\E}{\mathbb E}
\newcommand{\Prb}{\mathbb P}
\newcommand{\Var}{\operatorname{Var}}
\newcommand{\KL}{\operatorname{KL}}
\newcommand{\TV}{\operatorname{TV}}
\newcommand{\ind}{\mathbf 1}

\newcommand{\Hc}{\mathcal H}
\newcommand{\Ad}{\mathsf{A}}
\newcommand{\Pre}{\mathsf{P}}

\newtheorem{thm}{Theorem}
\newtheorem{prop}[thm]{Proposition}
\newtheorem{lem}[thm]{Lemma}
\newtheorem{cor}[thm]{Corollary}
\title{\bfseries\color{ink}The Value of Adaptive Follow-Up in Learning\\[4pt]from Selectively Verified Labels}
\author{\PaperAuthors\ifx\PaperAffiliation\empty\else\\[3pt]{\small\PaperAffiliation}\fi}
\date{}
\begin{document}
\renewcommand{\labelitemi}{$\bullet$}
\maketitle
\begin{abstract}
A random screening rule decides whether a training label is verified. Once verification closes, further rule evaluations can only explain why an item was selected. How much can such evaluations improve learning? We give matching minimax bounds for agnostic classification and prevalence estimation. Each positive triggers at least a fraction $a$ of a finite bank of rules. A fraction $b$ of the bank consists of publicly identified rules that always trigger. With $r(1-b)$ extra calls per item, sequential inspection gives an effective sample size of order $na$. Committing to all inspections after seeing the entire initial screen gives order $n\min\{a,b+ra^2\}$. These rates hold under a hard budget, allow arbitrary pooling and bias, and persist when only verified positives are disclosed and available for follow-up. At most $2+\lceil\log_2(1/a)\rceil$ rounds suffice for the sequential learning rate. A separate comparison with inverse weighting at the true inclusion probabilities gives a sharp adaptive variance factor and a different role for public rules. The lower bounds use populations whose ordinary verified labels have identical initial laws, then bound the information recovered from every jointly chosen list of inspections.
\end{abstract}

\section{Introduction}
A verifier has finished reviewing a collection of items. A training set now contains every feature vector and only the labels requested by a screening system. Compute is still available. Is there a statistical reason to spend it on examples whose labels are already known?

Consider a system that chooses a uniformly random representation of each image and sends the image for verification if a classifier fires. An image that would trigger under many representations is overrepresented among verified images. The fraction of representations that would trigger is the inclusion probability. Evaluating further representations of this same image can reveal how much weight its label deserves. A natural option is to stop at the next trigger. Another is to choose a list of evaluations in advance, so they can be run in one batch. We ask how the choice affects the best achievable error, even if the entire verified sample can be used to design the batch.

Two forms of coverage turn out to matter. A guarantee that every positive triggers at least one of $M$ rules protects it against exclusion. Knowing the identity of one rule that always triggers also supplies a random sample of labels. Those statements imply the same lower bound on positive inclusion probabilities. Their implications for learning can be very different.

\paragraph{An example.}
Take $r=1$, with no public rule and a guarantee of at least one trigger per positive. For a class of VC dimension $v$, expected excess error $\epsilon$ requires order $vM/\epsilon^2$ items with sequential follow-up and $vM^2/\epsilon^2$ with one batch, for sufficiently small $\epsilon$. Making one guaranteed rule public removes this gap, even with no paid follow-up for learning. Yet on the same model the worst-case variance inflation for unbiased batch estimation relative to known-probability weighting is still of order $\sqrt M$. The absolute and relative questions emphasize different populations.

\paragraph{Contributions.}
We characterize the minimax cost of committing to a single batch for inductive classification and for estimating the realized fraction of positives. Our upper bounds use sequential returns or a randomized prefix of a permutation. A matching lower bound applies even to joint algorithms that choose where to spend their entire budget after seeing all initial outcomes, including verified negatives. We then characterize the price of estimating unknown inclusion probabilities relative to a fixed oracle. We give an exact constant for adaptive unbiased estimation, an order characterization for batch estimation, and the change when bias is allowed. Finally we give an identification threshold for a deterministic cap on inspections per item and show that $O(1+\log(1/a))$ rounds suffice for the adaptive learning rate.

\paragraph{Related work.}
Horvitz--Thompson estimation corrects unequal inclusion probabilities \cite{ht}. Fattorini \cite{fattorini} adaptively replicates a sampling design to estimate inclusion probabilities. Reciprocal estimation has classical antecedents in sequential binomial estimation \cite{degroot}. Geometric resampling uses repeated draws to estimate inverse probabilities in online learning \cite{neu}. Finite order statistics \cite{oneill}, gap-based inverse sampling \cite{gap} and randomized truncation \cite{mcleish} supply further ingredients. The distinction here is that a rule can be inspected on a particular item, the original decisions are fixed, and we optimize over competing inspection policies.

A related image-recognition manuscript \cite{recognition} studies a uniform screen, verification, and the first circular return, including its variance relative to independent returns. We take that observation design and the one-return calculation as antecedents. Our questions concern minimax learning, joint allocation of follow-up calls, and the limits of competing estimators. No empirical finding from that manuscript is needed in the arguments.

Active testing \cite{kossen} and active statistical inference \cite{zrnic} allow a choice of labels to acquire. Here the label set is frozen. Positive-unlabeled learning under selection at random \cite{bekker} has risk bounds with propensity information \cite{coudray}. Our initial verifier can reveal either class, and hidden variation within a feature value may govern inclusion. The product of selection and a positive label supplies one-sided feedback, but the learner also sees verified negatives. Adaptive coin-mixture estimation \cite{lee} likewise allocates repeated observations among items. Its repeated flips, latent parameter classes and estimation targets differ from the finite indexed observations and missing labels studied here.

\section{Experiment and principal results}\label{sec:model}
There are $n\ge1$ rows. Row $i$ consists of observable features $X_i$, a binary label $Y_i$, and a fixed vector $A_i\in\{0,1\}^M$ of rule outputs. Of $M\ge2$ entries, $e$ known positions always equal one. We call these entries \emph{public} and the remaining $B=M-e$ entries \emph{ordinary}. Put
\[
 K_i=\sum_j A_{ij},\qquad p_i=K_i/M,\qquad
 1\le k\le M-1,\qquad 0\le e\le k,\qquad a=k/M,\quad b=e/M.
\]
The parameters $M,k,e$ and public indices are known. The only coverage assumption is $K_i\ge k$ when $Y_i=1$. The ordinary bits are otherwise unrestricted. Each row has its own vector, even when features coincide. A fresh ordinary bit is accessible only by an indexed query.

\paragraph{Screen and follow-up.}
Independent uniform indices $I_i\in[M]$ are drawn. The learner sees every $X_i,I_i,D_i=A_{iI_i}$, and $Y_i$ whenever $D_i=1$. Write $G_i=D_iY_i$, setting it to zero on a miss. Subsequent queries return only bits of $A_i$. Public and cached entries cost nothing. Write $C$ for the number of fresh ordinary entries inspected after the screen. For an integer $1\le r\le M-1$ the budget is
\begin{equation}\label{eq:cost}
 \E[C\mid (X_i,Y_i,A_i)_{i=1}^n]\le nr(1-b)
\end{equation}
on every admissible input, averaging over the initial draws and private randomness. We also study the hard cap $C\le\lfloor nr(1-b)\rfloor$ almost surely. The common initial screen costs $n(1-b)$ ordinary evaluations in expectation and verifies $\sum_i p_i$ labels in expectation. Both quantities are excluded from $C$.

An \emph{adaptive} procedure ($\Ad$) may choose the next query from all previous replies. A \emph{precommitted} procedure ($\Pre$) sees the entire initial screen and uses arbitrary randomness to choose a joint list of queries before seeing any follow-up answers. It pays for the entire list of fresh entries. Both may pool resources, use all replies, and inspect any rows. A precommitted design here is adaptive to the initial screen. The comparison concerns adaptation \emph{within follow-up}.

\paragraph{Targets.}
For learning, rows are i.i.d. from an arbitrary admissible law $P$. The predictor sees only a new $X$ at test time. Let $L_P(f)=\Prb_P(f(X)\ne Y)$ and fix a binary class $\Hc$ with finite VC dimension $v\ge1$, with the usual measurability assumptions for empirical minimization and suprema. For $s\in\{\Ad,\Pre\}$ set
\[
 \mathcal E_s=\inf_{\widehat f\ \text{in }s}\sup_P
 \E\,[L_P(\widehat f)-\inf_{f\in\Hc}L_P(f)].
\]
Improper learners are allowed. For prevalence, fix all rows and write $\pi=n^{-1}\sum_iY_i$. Define $\mathcal M_{s,q}=\inf_{\widehat\pi\ \text{in }s}\sup_{\text{pools}}\E|\widehat\pi-\pi|^q$ for $q=1,2$, where the infimum is over all estimators in the stated class. All constants in $\asymp,\lesssim,\gtrsim$ are absolute. Write $x\wedge y=\min(x,y)$ and $x\vee y=\max(x,y)$.
\begin{thm}[Learning and estimation]\label{th:main}
Let
\begin{equation}\label{eq:info}
 \lambda_{\Ad}=a,\qquad \lambda_{\Pre}=a\wedge(b+ra^2).
\end{equation}
Under either expected or hard follow-up budgets, for both classes,
\begin{align}
 \mathcal E_s&\asymp 1\wedge\sqrt{v/(n\lambda_s)},\label{eq:learn}\\
 \mathcal M_{s,2}&\asymp 1\wedge\frac{1-a}{n\lambda_s},&
 \mathcal M_{s,1}&\asymp (1-a)\wedge\sqrt{\frac{1-a}{n\lambda_s}}.\label{eq:est}
\end{align}
\end{thm}
When $ra\ll1$, comparing $b$ to $ra^2$ determines whether the public observations affect the batch rate. In particular a public rule need not close the gap if $k$ grows. For $r=e=1$ and $k$ of order $\sqrt M$, the sample size ratio for a fixed small excess error is of order $\sqrt M$.

The factor $1-a$ in the prevalence rates reflects the realized target. At nearly complete coverage the unverified positive mass is small. Inductive prediction still incurs ordinary supervised sampling error. For estimating $\Prb_P(Y=1)$ under i.i.d. sampling the corresponding mean squared error is $\asymp 1\wedge 1/(n\lambda_s)$, as shown below.

\begin{center}\small
\begin{tabular}{@{}lccc@{}}
\toprule
Coverage & $\lambda_{\Ad}$ & $\lambda_{\Pre}$ & Batch variance factor$^{*}$\\
\midrule
$k=1,\ e=0$ & $1/M$ & $r/M^2$ & $M/r$\\
$k=1,\ e=1$ & $1/M$ & $1/M$ & $\sqrt{M/r}$\\
$k$ arbitrary, $e=0$ & $a$ & $a\wedge ra^2$ & $1\vee 1/(ra)$\\
$k$ arbitrary, $e=k$ & $a$ & $a$ & $1\vee 1/\sqrt{ra}$\\
\bottomrule
\end{tabular}\\[3pt]
\footnotesize $^{*}$Order for unbiased estimation, defined in Section~\ref{sec:oracle}.
\end{center}

\section{Where a batch loses information}\label{sec:info}
We first prove the lower bounds. They have two sources. Even full knowledge of each bank cannot recover the unverified labels. In addition, the labels from ordinary initial hits can carry no information about a change in prevalence unless they are linked to further observations from the same row.

\paragraph{Missing labels.}
Give every row the same known bank with $K=k$. A label is revealed with probability $a$ independently of its value. To lower bound classification error, distribute $X$ uniformly on $v$ shattered points and let the label mean at point $l$ be $1/2+\sigma_l\theta$ for $\sigma\in\{-1,1\}^v$ and $0<\theta\le1/4$. Flipping one sign changes the transcript KL divergence by at most $c_0 n a\theta^2/v$, since the expected number of revealed labels there is $na/v$. Further evaluations are deterministic given the bank. Taking $\theta$ a small constant times $1\wedge\sqrt{v/(na)}$ forces a constant fraction of sign errors by the testing argument below. For population mean estimation take just one point. The corresponding absolute error is $\gtrsim 1\wedge 1/\sqrt{na}$.

\paragraph{A perturbation hidden from the ordinary screen.}
For an integer $j\ge1$ with $2j\le B$ and $e+j\ge k$, choose one of three types uniformly and place its ordinary hits uniformly among the $B$ positions. Conditional on the type, draw the label independently of the placement as follows.
\begin{center}
\begin{tabular}{@{}lccc@{}}
\toprule
Type $h$ & 1 & 2 & 3\\
\midrule
Ordinary hits & $j$ & $2j$ & $B$\\
Slope $u_h$ & $1$ & $-1/2$ & $0$\\
$\Prb_\theta(Y=1\mid h)$ & $1/2+\theta$ & $1/2-\theta/2$ & $1/2$\\
\bottomrule
\end{tabular}
\end{center}
For $|\theta|\le1/4$ this is a valid law with mean $1/2+\theta/6$. On an ordinary initial hit, the type probabilities are proportional to $(j,2j,B)$. The label perturbation cancels because $j-2j/2=0$. On a miss, the label is hidden. The third type keeps ordinary hits common. This prevents a batch from identifying the rare informative rows cheaply. A public initial hit, in contrast, provides direct information.

\begin{lem}[Information in a joint list]\label{lem:info}
For independent rows from the construction and any precommitted policy, let $Q_\theta$ be the transcript law including its random seed. One may additionally reveal the type on every public start. With $|\theta|\le1/4$, put
\[
 \Lambda_j=4b+\frac{8rj^2}{M(B-1)}.
\]
Then the Fisher information at zero is at most $n\Lambda_j$, and
$\KL(Q_\theta\Vert Q_{-\theta})\le 8\theta^2 n\Lambda_j$.
For independent rows conditional on features with local parameters $\sigma_l\theta$, the sum of KL divergences from a given sign vector to its single-coordinate flips obeys the same KL bound.
\end{lem}
\begin{proof}
A family with density $1+\theta S$ relative to its law at zero and $|S|\le2$ has information $\E_0 S^2$ at zero. Its divergence between opposite parameters is bounded by the chi-squared divergence, at most $8\theta^2\E_0 S^2$. The initial observation with type revealed on public starts has information at most $4b$, since only public starts have a nonzero score. Follow-up answers on public starts add none given the type. Misses add none because their hidden labels are integrated out.

Condition on all gates, features, revealed types on public starts, and the seed. The list is now fixed and answers are independent across rows. For an ordinary hit with observed label $y$, let $P_m$ denote the answer law for its $d$ planned ordinary inspections given $m$ ordinary hits in the row, including the initial hit. The conditional law at zero is
\[
 F_0=(jP_j+2jP_{2j}+BP_B)/(B+3j).
\]
Its derivative is $2(2y-1)j(P_j-P_{2j})/(B+3j)$. Thus the conditional score $S$ is bounded by two and
\begin{equation}\label{eq:local}
 \E_0 S^2\le2\E_0|S|=\frac{8j}{B+3j}\TV(P_j,P_{2j})
 \le\frac{8d j^2}{(B+3j)(B-1)}.
\end{equation}
Indeed, couple nested uniform sets of $j-1$ and $2j-1$ other hits. The replies agree unless the list meets one of the $j$ extra hits. The union bound gives the last inequality. A policy which stops in response to replies would invalidate this fixed-list step.

Sum conditional informations by orthogonality of centered scores, or divergences by the chain rule. Under the relevant first law, the sum of expected list lengths is at most $nrB/M$. This proves both inequalities. For neighboring sign vectors only rows at the flipped feature contribute, conditional on the same initial data and seed. Summing over the coordinates counts every row and each planned inspection at most once. Enrichment can always be ignored by the original algorithm.
\end{proof}

\paragraph{Testing and classification.}
If $a\le1/4$, take $j=k$. Then $2j\le B$, $B-1\gtrsim M$ and $\Lambda_j\lesssim b+ra^2$. Use the construction independently at each of the $v$ shattered points with local parameter $\sigma_l\theta$. For any prediction rule let $\widehat\sigma_l$ be the sign of its decision there. For each pair of neighboring laws the two probabilities of a sign error sum to at least one minus their total variation distance. Average over uniform signs and coordinates. Pinsker's inequality and Jensen's inequality give
\begin{equation}\label{eq:test}
 2^{-v}\sum_\sigma\frac1v\sum_l\Prb_\sigma(\widehat\sigma_l\ne\sigma_l)
 \ge\frac12\left(1-\sqrt{\frac{1}{2^{v+1}v}
 \sum_{\sigma,l}\KL(Q_\sigma\Vert Q_{\sigma^{(l)}})}\right),
\end{equation}
where $\sigma^{(l)}$ flips sign $l$. Choose $\theta=c\,(1\wedge\sqrt{v/[n(b+ra^2)]})$ for a sufficiently small absolute $c$. Lemma~\ref{lem:info} gives a constant error fraction. The excess risk is $\theta/3$ times that fraction since the Bayes rule on this support belongs to the class. In the known-bank construction the multiplier is $2\theta$. Combining the bounds gives \eqref{eq:learn} from below. For $a>1/4$, $\lambda_{\Pre}\ge a^2\ge a/4$ and the known-bank bound suffices.

\paragraph{Population versus pool prevalence.}
Taking one feature in the same tests and deciding the sign by thresholding at $1/2$ gives absolute error at least a constant times $1\wedge(n\lambda_s)^{-1/2}$ for the population mean. To transfer this to the realized pool when $a\le1/2$, denote the worst-case expected absolute pool error of any given procedure by $D$. Under any i.i.d. law its population error is at most $D+1/(2\sqrt n)$. The following elementary lower bound absorbs the second term.

Give all rows the same known $k$-hit bank and independent fair labels. Conditional on $m$ missing labels the unknown sum is $\mathrm{Bin}(m,1/2)$. Its expected absolute deviation from a median is at least $c\sqrt m$ by symmetry and the second and fourth moments of a Rademacher sum. Indeed these moments are $m$ and $3m^2-2m$, so the squared sum exceeds $m/2$ with probability at least $1/12$ for $m>0$. Here $m\sim\mathrm{Bin}(n,1-a)$. For mean $z=n(1-a)\le1$, $\Prb(m\ge1)\ge1-\exp(-z)\gtrsim z$. For $z\ge1$, $\E m^2\le 2z^2$ gives $\Prb(m\ge z/2)\ge1/8$. Consequently
\[
 D\gtrsim (1-a)\wedge\sqrt{(1-a)/n},\qquad
 \sup_{\text{pools}}\E(\widehat\pi-\pi)^2\ge (1-a)/(4n),
\]
where the second assertion uses the conditional variance. For $a\le1/2$, $D\gtrsim n^{-1/2}$, so the population lower bound transfers up to constants. Squaring gives the desired squared-error lower bound there. For $a>1/2$ both $\lambda_s$ are bounded below by $1/4$, so the two displayed bounds already suffice. This proves all lower bounds of Theorem~\ref{th:main}.

\section{How to spend the follow-up budget}\label{sec:upper}
We work on one fixed positive row, suppressing subscripts. On a hit, permute the other $M-1$ entries uniformly and let $L$ be the position of the next hit, with $L=M$ if there is none. Write $\E_+$ and $\Prb_+$ for conditioning on the initial hit. The remaining $K-1$ hit positions form a uniform subset for every initial hit. For $0\le t\le M-1$,
\begin{equation}\label{eq:gap}
 \Prb_+(L>t)=\frac{\binom{M-1-t}{K-1}}{\binom{M-1}{K-1}},\qquad
 \E_+L=1/p,\qquad
 \E_+(L-1)^2\le 2(1-p)/p^2 .
\end{equation}
Use zero for infeasible binomial coefficients. The mean follows by summing the tail. The second moment follows from the gap calculation in Appendix~\ref{app:order}. Set $Z=GW$, defined as zero without work when $G=0$. Whenever $\E_+W=1/p$ on positives,
\begin{equation}\label{eq:var}
 \E Z=Y,\qquad \Var Z=(1-p)/p+p\Var_+(W)\quad(Y=1).
\end{equation}

\paragraph{Sequential follow-up.}
Take $W=L$, stopping at the first return or exhaustion. The expected number of fresh calls is at most $1-b$ by the counting argument in Section~\ref{sec:oracle}. Its second moment is at most $\E_+[L^2]p\le 2/p$ on a positive. The variance of $Z$ is at most $2(1-p)/p$.

\paragraph{A randomized batch.}
When $b\le1/2$, draw a prefix length $N\in\{0,\ldots,M-1\}$ independently of the permutation with survival probabilities
\[
 h_t=\Prb(N\ge t)=q(1-a/4)^{t-1},\quad
 q=1\wedge(ra/8),\qquad 1\le t\le M-1 .
\]
Buy the entire prefix and use
\begin{equation}\label{eq:roulette}
 W=1+\sum_{t=1}^{N}\frac{\ind\{L>t\}}{h_t}.
\end{equation}
Each term has the mean of the corresponding survival indicator. We have $\E N\le 4q/a\le r/2$ and $\E N^2\le 32q/a^2\lesssim r/a$. Moreover,
\begin{equation}\label{eq:roulettevar}
 \E_+(W-1)^2
 \le 2\sum_{s=1}^{M-1}\Prb_+(L>s)\sum_{t=1}^s h_t^{-1}
 \lesssim \frac{1-p}{q p^2}.
\end{equation}
For $K\ge2$, the first factor of the survival probability in \eqref{eq:gap} is at most $2(1-p)$. Each subsequent factor is at most $\exp(-p/2)$. Since $-\log(1-a/4)\le a/3$, the sum is bounded by a constant times $(1-p)q^{-1}\sum_{s\ge1}s\exp[-p(s-1)/6]$. For $K=1$, $a=p=1/M$ and $h_t^{-1}\le\exp(1/3)/q$, giving the same order. Equation~\eqref{eq:var} gives variance at most a constant times $(1-p)/(pq)$.

\paragraph{Using the public labels.}
If $b\ge ra^2$, use $Z=Y\ind\{I\text{ public}\}/b$ without inspections. Its variance on positives is $(1-b)/b$, and $1-b\le 1-a^2\le 2(1-a)$. If $b<ra^2$ and $b\le 1/2$, use \eqref{eq:roulette}. If $b>1/2$, a further option is to inspect just the next position on a public start and take
\begin{equation}\label{eq:one}
 W=1+\frac{M-1}{e}\ind\{I\text{ public},L>1\}.
\end{equation}
This costs at most $eB/[M(M-1)]\le 1-b$ in expectation. Conditional on a hit, the public indicator is independent of $L$ and has mean $e/K$. Hence $\E_+(W-1)=(1-p)/p$ and $W-1\le 1/b$. This gives variance $O((1-p)/p)$ for $b>1/2$. These choices and the sequential rule show on every row that
\begin{equation}\label{eq:moments}
 \E Z=Y,\qquad \Var Z\lesssim (1-a)/\lambda_s,\qquad
 \E Z^2\lesssim 1/\lambda_s .
\end{equation}
For $b>1/2$ we may also use \eqref{eq:one} adaptively for prevalence. For learning when $b>1/2$ we simply use the public labels since a bounded second moment suffices.

\paragraph{Estimation and learning.}
Use independent row randomizations. Average $Z_i$ and project onto $[0,1]$ for the squared-error bound. For absolute error also consider the mean of $G_i$, which undercounts the pool by at most $1-a$ in expectation. Choose the better theoretical bound. For a population mean the i.i.d. second moment in \eqref{eq:moments} gives the claimed upper bound.

For classification minimize the empirical average of
\begin{equation}\label{eq:loss}
 f(X_i)+Z_i(1-2f(X_i)).
\end{equation}
Its expectation is $L_P(f)$, since $\E[Z_i\mid X_i,Y_i,A_i]=Y_i$. Subtract the term $Z_i$ common to all candidates before bounding the excess. Symmetrization and the empirical minimization inequality give an expected excess bounded by
\[
 \frac4n\E\sup_{f\in\Hc}\left|\sum_{i=1}^n\epsilon_i(1-2Z_i) f(X_i)\right|
 \lesssim \frac{\sqrt v}{n}\E\left[\sum_i(1-2Z_i)^2\right]^{1/2}
 \lesssim\sqrt{v/(n\lambda_s)},
\]
where $\epsilon_i$ are independent Rademacher signs. Appendix~\ref{app:vc} gives the weighted VC argument. No upper bound on the largest realized weight enters this rate.

\paragraph{A deterministic total cap.}
To leave slack, independently activate each row with probability $1/4$. For an activated row run its procedure, and use $Z'=G+4\ind\{\text{active}\}(Z-G)$, evaluating the difference only if active. For procedures that make no calls one can keep $Z$ unchanged. The mean and orders in \eqref{eq:moments} are preserved by $\E(Z-G)^2\le 2\Var Z+2\E(Y-G)^2$ and $\E(Y-G)^2\le1-a$. Couple this independent construction with a capped one. If it would exceed the cap, discard the corrections and use the mean of $G_i$ for prevalence or any fixed classifier for learning. A batch checks its list length before purchasing. A sequential policy aborts immediately before the first unaffordable call.

For $b\le1/2$ the uncapped cost has mean at most $nr(1-b)/4$ and variance $O(nr/a)$ by the preceding second moments. Chebyshev gives overflow probability $O(1/(nra))$. This suffices for learning. For estimation, the gate mean has variance at most $(1-a)/n$ and absolute bias at most $1-a$. On overflow its squared error contributes at most
\begin{equation}\label{eq:overflow}
 2(1-a)/n+2(1-a)^2\Prb(\text{overflow})
 \lesssim (1-a)/(n\lambda_s).
\end{equation}
For $b>1/2$ use \eqref{eq:one} for prevalence. The cost variance is at most $n(1-b)$, giving probability $O(1/[nr^2(1-b)])$. Equation~\eqref{eq:overflow} still follows since $1-a\le 1-b$. Learning uses the public labels alone in this case. The population mean bound follows by adding the sampling variance of the realized mean, using the squared triangle inequality. These arguments prove Theorem~\ref{th:main}.

\section{Efficiency relative to known inclusion probabilities}\label{sec:oracle}
Absolute risk emphasizes poorly covered populations. To ask how much precision is lost on \emph{each} fixed pool, compare with the Horvitz--Thompson total $U_O=\sum_iG_i/p_i$ on the same initial draws, using zero for unverified terms. Write
\[
 T=\sum_iY_i,\qquad V=\Var U_O=\sum_{i:Y_i=1}(1-p_i)/p_i .
\]
For each policy class define $R_s$ as the infimum of $R$ such that an estimate $U$ satisfies $\E(U-T)^2\le RV$ on every fixed pool. Write $R_s^0$ for the infimum with the extra requirement $\E U=T$. Both require exactness at $V=0$. We use the \emph{expected} budget \eqref{eq:cost} throughout this section. The reference is one estimator with known probabilities, without any optimality premise about that estimator.

\begin{thm}[Oracle comparison]\label{th:oracle}
Put $H=1\vee\min\{1/(ra),1/\sqrt{rb}\}$ with $1/0=+\infty$. Then
\begin{align}
 R_{\Ad}^0&=\frac{M-1}{M}\left(1+\frac1r\right),&
 R_{\Pre}^0&\asymp H,\label{eq:unbiased}\\
 R_{\Ad}&\asymp 1,&
 R_{\Pre}&\asymp 1\vee\min\{H,\sqrt{n/r}\}.\label{eq:biased}
\end{align}
\end{thm}
The distinction in \eqref{eq:biased} matters for small pools. With $e=k=1$ the batch penalty in \eqref{eq:unbiased} is of order $\sqrt{M/r}$, while the penalty with bias is of order $1\vee\sqrt{(M\wedge n)/r}$. The harder pools for this comparison need not have the smallest allowed $K$.

\paragraph{Exact adaptive construction.}
On $G=1$ inspect a uniform permutation of the other entries up to its $r$th hit. If reached at position $T_r$, take $W=T_r/r$. Otherwise the full count is known and $W=M/K$. For $K>r$, finite order-statistic moments give
\[
 \E_+T_r=rM/K,\qquad \Var_+T_r=\frac{r(K-r)M(M-K)}{K^2(K+1)}.
\]
The proof in Appendix~\ref{app:order} and \eqref{eq:var} yield
\begin{equation}\label{eq:profile}
 \Var Z=\frac{M-K}{K}\left(1+\frac{(K-r)_+}{r(K+1)}\right)
 \qquad (Y=1).
\end{equation}
The factor increases weakly up to $K=M-1$, where it gives \eqref{eq:unbiased}. Independent rows give the same total guarantee. To count paid calls, take a random circle with a uniform starting vertex. For $K>r$ the paths from all hits to their $r$th successors, excluding the starting vertex and including the last, cover each index exactly $r$ times. Thus the sum of costs over the $M$ starts equals $rB$. For $K\le r$, exhaustion gives $KB-(K-e)\le rB$. This verifies \eqref{eq:cost}.

\paragraph{A matching obstruction with arbitrary pooling.}
Start with every label and bit one. The total estimate must be $n$ almost surely. Flip an independently uniform ordinary position of an independently uniform row to zero, retaining all labels. Use identical gates and random seed in both runs. If the gate finds the defect (event $D$, probability $1/M$), changing the label of that row to zero produces the same observations on $D$ and has $V=0$. Hence $U=n-1$ there. If a follow-up finds the defect (event $F$), the paths were identical until discovery, so
\[
 h=\Prb(F)=\frac{\E_{\rm base} C}{nB}\le r/M.
\]
Elsewhere $U=n$. These events are disjoint because each follow-up counts only fresh calls. On the defective pool $V=1/(M-1)$. The contribution from $D$ alone gives $R_s\ge(M-1)/M$ for biased estimates too. Unbiasedness forces $\E[(U-n)\ind_F]=1/M$. Cauchy--Schwarz gives
\[
 \frac{R}{M-1}\ge\E(U-n)^2\ge\frac1M+\frac1{M^2h}\ge\frac1M+\frac1{Mr}.
\]
All defective pools are admissible since $k\le M-1$. Appendix~\ref{app:slack} quantifies sensitivity to an additive error allowance.

\paragraph{Batch lower bounds.}
Take $x=j/M$ in Lemma~\ref{lem:info}, with $j\ge k$, $x\le1/8$ and $b\le rx^2$. Then $B-1\gtrsim M$ and $\Lambda_j\lesssim rx^2$. All rows have $K\ge j$, so $\E V\le n/x$. For an unbiased procedure the derivative at zero of $\E_\theta U$ is $n/6$. Cauchy--Schwarz applied to the transcript score gives
\begin{equation}\label{eq:cr}
 \frac{n}{36\Lambda_j}\le \Var_0 U
 \le n/4+Rn/x .
\end{equation}
The upper bound uses total variance, conditioning on the realized pool. Differentiation is legitimate since the mixture over fixed pools and gate outcomes is finite, with a parameter-independent algorithm for each input. For estimates allowing bias, testing $\theta=\pm c(1\wedge(nrx^2)^{-1/2})$ by Lemma~\ref{lem:info} gives, for some absolute $c_1>0$,
\begin{equation}\label{eq:biasedlower}
 c_1\min\{n,1/(rx^2)\}\le 2R/x+1/2.
\end{equation}
Indeed, the lower bound on squared population error is of order $1\wedge1/(nrx^2)$, whereas $\E(U/n-\E_\theta Y)^2\le 2R/(nx)+1/(2n)$.

Set $H'=H$ for unbiased estimates and $H'=1\vee(H\wedge\sqrt{n/r})$ otherwise. If $H'\le 32$, the one-defect bound suffices up to constants. Otherwise use $j=\lceil M/(rH')\rceil$. Then $j\ge k$, $1/(rH')\le x\le 2/(rH')$, and $b\le rx^2$. In the biased case $n\ge1/(rx^2)$ because $H'\le\sqrt{n/r}$ in this regime. Multiplication of \eqref{eq:cr} (after division by $n$) or \eqref{eq:biasedlower} by $x$ gives $R+1\gtrsim H'$. The one-defect bound absorbs the additive constant.

\paragraph{Batch upper bounds.}
Equation~\eqref{eq:roulettevar} gives factor $O(1\vee1/(ra))$ for $b\le1/2$. A public start permits a different correction. For a cutoff $t$, use
\begin{equation}\label{eq:public}
 W_t=\min(L,t)+\frac{M-t}{e}\ind\{I\text{ public},L>t\}.
\end{equation}
The second term exactly restores the truncated mean since $\E_+(L-t)_+=(M-t)\Prb_+(L>t)/K$. Always buy the prefix on public starts, and on ordinary starts subsample the increment $\min(L,t)-1$ with inverse probability weighting. Choosing $t$ of order $\min\{1/b,\sqrt{r/b}\}$ gives factor $O(1\vee1/\sqrt{rb})$. Finally, if bias is allowed use a subsampled prefix of order $\sqrt{nr}$ without the public correction. The total squared bias divided by $V$ is $O(n/t)$ and the variance factor is $O(1+t/r)$. Appendix~\ref{app:batch} provides the cutoffs, costs and proofs, completing Theorem~\ref{th:oracle}.

\section{How deep must follow-up be?}\label{sec:depth}
A cap on calls for a particular row is different from the hard total budget in Theorem~\ref{th:main}. The distinction persists even if the only objective is consistency.
\begin{thm}[Depth threshold]\label{th:depth}
Fix $M,k,r$ and require at most $d$ fresh follow-up calls per row. With $e=0$, uniform consistency for prevalence and agnostic VC learning as $n\to\infty$ is possible exactly when $d\ge M-k$. With $e\ge1$, depth zero suffices. These statements hold for both policy classes and either total budget.
\end{thm}
\begin{proof}
With a public rule, use just the public starts. Otherwise $L\le M-k+1$ on a selected positive, so all survival indicators after $M-k$ in \eqref{eq:roulette} vanish. Shortening the prefix to $M-k$ preserves the means and bounds, including the hard-budget conversion.

For necessity take $d<M-k$ and constant features. Let $K$ be uniform on $\{k,\ldots,M\}$, place hits uniformly given $K$, and give labels means $1/2\pm c_K$ in two populations. Choose $|c_K|\le1/4$ satisfying
\[
 \sum_{K=k}^M c_K K^l=0\quad(1\le l\le d+1),\qquad
 \sum_{K=k}^M c_K\ne0.
\]
Such a vector exists since the constant vector lies outside the span of these power vectors. Otherwise a polynomial of degree at most $d+1<M-k+1$ with nonzero constant term would vanish at all $M-k+1$ points. Project the constant vector onto the orthogonal complement and rescale.

Conditional on a gate hit and $K$, the sequence of replies to fresh queries is sampling without replacement from $K-1$ hits in $M-1$ positions. One can generate $d$ replies per row in advance, feeding the next reply whenever that row is queried at a fresh position. Conditional exchangeability makes this valid under arbitrary interleaving. For any string with $s$ hits its probability conditional on the gate hit is
\[
 \frac{(K-1)_{\underline{s}}(M-K)_{\underline{d-s}}}{(M-1)_{\underline d}},
\]
where the underline denotes falling factorials. Multiplication by $K/M$ gives a polynomial of degree at most $d+1$ with zero constant term. The two populations therefore give identical joint laws of the initial hit, revealed label and entire reply sequence. On a miss the hidden label integrates out. The full transcript laws agree for every $n$.

The two population means differ by a fixed positive amount in absolute value and lie on opposite sides of $1/2$. This precludes consistent mean estimation and, on a shattered singleton, consistent classification. The realized fraction concentrates about the population mean, so uniform consistency on deterministic pools would contradict the same construction.
\end{proof}

\section{What if only positive labels are disclosed?}
Suppose instead that the initial record is just $(X_i,I_i,G_i)$. A zero conflates an ordinary miss with a verified negative, and only rows with $G_i=1$ can be queried again. On a public draw the index still reveals that verification took place. Equivalently, on positives there is a latent set of at least $k$ triggering indices containing the $e$ public ones. On negatives the one-sided signal is always zero.
\begin{cor}[Positive-unlabeled observations]\label{cor:pu}
Theorems~\ref{th:main}, \ref{th:oracle} and \ref{th:depth} continue to hold under this restriction, including the exact constant in \eqref{eq:unbiased}.
\end{cor}
\begin{proof}
A learner with the richer transcript can discard verified negatives and forbid follow-up on zeros. Consequently every lower bound continues to apply. Conversely all proposed procedures inspect only rows with $G_i=1$. The public-label estimator can be written as $G_i\ind\{I_i\text{ public}\}/b$. The independent randomizations, budget checks and fallback rules require no further label information. Negative rows have zero contribution to the reference variance in either formulation.
\end{proof}
This conclusion is a minimax statement. A particular population could make verified negatives valuable. The restriction on revisiting zeros is crucial because discovering a new positive after a zero would change which individuals can ever become labeled.

\section{Can the sequential procedure be batched?}
\begin{prop}[A bound on the number of rounds]\label{prop:rounds}
All adaptive rates in Theorem~\ref{th:main} are achievable in at most $2+\lceil\log_2(1/a)\rceil$ rounds of follow-up, including under a hard total budget. A round commits to a joint list based only on the initial screen and earlier rounds.
\end{prop}
\begin{proof}
For $b>1/2$ one round suffices by \eqref{eq:one} and the public-label learning rule. Otherwise use the random prefix \eqref{eq:roulette} with $q=1$. The variance calculation \eqref{eq:roulettevar} gives the required moments. We only need to read through the first hit since later summands vanish.

Let $m=\lceil 1/a\rceil$. For each selected positive, buy successive blocks up to cumulative lengths $1,2,4,\ldots$, clipping the last at $m$ and all lengths at $N$. After each round drop rows with a hit in the block or an exhausted prefix. At length $m$, buy the rest of each surviving prefix in one final round. The computed weight is unchanged. The number of positions inspected on a selected row is at most
\[
 2L+N\ind\{L>m\}.
\]
The independence of $N$ and $L$ and the inequality $p\Prb_+(L>m)\le p\E_+L/m\le a$ give unconditional mean cost at most $2+4=6$. The second moment is at most $8p\E_+L^2+2a\E N^2\le80/a$. Activate rows independently with probability $1/64$ and multiply the increment over $G$ by $64$ on active rows, as in Section~\ref{sec:upper}. The expected cost is at most $6n/64\le nr(1-b)/4$. The same overflow proof applies, checking affordability of a whole round before buying it. All rows can advance synchronously and the number of rounds is at most $2+\lceil\log_2 m\rceil=2+\lceil\log_2(1/a)\rceil$.
\end{proof}

\section{Discussion}
A fixed screen can leave enough information for supervised learning even when the learner has no propensity model. Under the weakest coverage guarantee, $k=1$ and $e=0$, the cost of committing to a single batch is a factor $M/r$ in required sample size. A public route changes the effective sample size by contributing a directly usable sample. In the oracle comparison it also supplies a way to correct a truncated return. The two benefits have different scales.

The comparison has limits. The learner cannot request more labels, choose the original screening distribution, or derive hidden outputs from known rules and features. Access to scores, common structure across banks, or a deterministic bank recoverable from the observed features could weaken the lower bounds. The positive coverage bound is assumed known. The guarantees concern expected error and the number of calls or rounds. Actual latency depends on the system. Repeated independent one-sided labeling with arbitrarily small positive probabilities and the ability to revisit misses is a different experiment. Its minimax rates require separate analysis. Theorem~\ref{th:main} rules out a single batch in some regimes. Whether the round bound in Proposition~\ref{prop:rounds} can be reduced in those regimes remains open.

\clearpage
\section*{AI usage}
OpenAI ChatGPT and a Codex assistant based on GPT-6 were used for mathematical constructions and proof arguments, exposition, and finite arithmetic checks.

\clearpage
\appendix

\section{Finite return moments}\label{app:order}
Conditional on selection and any starting hit, suppose $K>r$. In the random permutation the numbers of zeros before, between and after its $K-1$ hits form a uniform weak composition of $M-K$ into $K$ parts. Set $H_r=T_r-r$, the sum of the first $r$ parts. Its marked generating function, before normalization and extraction of the coefficient of $z^{M-K}$, is
\[
 (1-uz)^{-r}(1-z)^{-(K-r)}.
\]
Differentiate in $u$ once and twice, evaluate at one, extract the coefficient and divide by $\binom{M-1}{K-1}$. This gives
\[
 \E_+H_r=\frac{r(M-K)}K,\qquad
 \E_+[H_r(H_r-1)]=\frac{r(r+1)(M-K)(M-K-1)}{K(K+1)} .
\]
Taking the variance gives the moments in Section~\ref{sec:oracle}. For $K\le r$ the weight is exact conditional on selection. For $r=1$, $K=1$ we have $L=M$ deterministically. Combining the formulas gives $\E_+L^2\le 2/p^2$ and $\E_+(L-1)^2\le 2(1-p)/p^2$ also in this endpoint case. When $K>r$ the weight is a multiple of an order statistic of a uniform finite sample, as studied in \cite{oneill}.

\section{Weighted empirical process bound}\label{app:vc}
Fix the sample $X_i$ and real coefficients $w_i$. For independent symmetric signs let $V_f=\sum_i\epsilon_i w_i f(X_i)$. When $D^2=\sum_iw_i^2$ is zero the bound is immediate. Otherwise let $\nu$ give mass $w_i^2/D^2$ to index $i$. For the empirical restrictions of the binary class,
\[
 d(f,g)^2=\sum_i w_i^2(f(X_i)-g(X_i))^2
 =D^2\nu\{i:f(X_i)\ne g(X_i)\}.
\]
The VC packing bound \cite{haussler} yields a $d$-net at radius $D\eta$ with log cardinality at most $C v\log(C/\eta)$ for $0<\eta\le1$. For rational masses this follows by replicating indices in their proportions and applying the Hamming bound at relative separation $\eta^2$. For general masses approximate by rationals on the finite set of restrictions, keeping at least half the separation for every pair in a packing.

Choose nets at radii $D2^{-l}$ for $l\ge1$ and a single point for level zero. Project each restriction onto these nets. Consecutive projections have distance at most $3D2^{-l}$ and their possible pairs have log cardinality $O(v(l+1))$. The increments $V_f-V_g$ have moment generating functions bounded by $\exp(t^2d(f,g)^2/2)$ at $t$, by independence and $\cosh(u)\le\exp(u^2/2)$. The expected maximum absolute increment over $N$ such pairs is bounded by the largest distance times $\sqrt{2\log(2N)}$, by the exponential moment bound. Telescope until the finite restrictions agree on all nonzero coordinates. The base point contributes at most $D$ in expectation, so
\[
 \E_\epsilon\sup_f|V_f|\le D+C D\sum_{l\ge1}2^{-l}\sqrt{v(l+1)}
 \lesssim D\sqrt v .
\]
This proof allows the coefficients to be arbitrarily correlated with the features before conditioning. In Section~\ref{sec:upper} independent row samples are used before the budget conversion. Symmetrization there follows by introducing an independent copy of the sample, applying Jensen to the supremum and exchanging each pair independently. Truncation on overflow is handled separately, after the independent-sample argument.

\section{Batch policies for relative error}\label{app:batch}
\subsection{Correction with public starts}
For $e>0$ the expectation removed by truncating the gap is
\begin{align}
 \delta_t&=\E_+(L-t)_+
 =\frac{\binom{M-t}{K}}{\binom{M-1}{K-1}}
 =\frac{M-t}{K}\Prb_+(L>t)\nonumber\\
 &=\frac{M}{K}\frac{\binom{M-t}{K}}{\binom{M}{K}}
 \le \frac{1-p}{p}\exp[-p(t-1)] \qquad(1\le t\le M).\label{eq:delta}
\end{align}
For $t=M$ use $\Prb_+(L>M)=0$. The first identity follows by summing \eqref{eq:gap}. For the inequality, expand the binomial ratio as the probability of avoiding all hits in $t$ draws, keeping the first factor $1-p$ exact. Independence of the public start indicator and $L$ gives \eqref{eq:public}.

If $b>1/4$, use \eqref{eq:one} at cost at most $1-b$. Its variance factor is bounded by $1+1/b$ using $\Var_+ W\le \E_+(W-1)^2\le b^{-1}(1-p)/p$ in \eqref{eq:var}. For $0<b\le1/4$ choose
\[
 t=\left\lfloor\min\{1/(4b),\sqrt{r/b}\}\right\rfloor,\qquad
 q=1\wedge r/(2t).
\]
Here $1\le t\le M-1$. Given a public start buy the entire prefix and use \eqref{eq:public}. On an ordinary hit buy it with independent probability $q$ and use $1+(\min(L,t)-1)/q$ when purchased, otherwise one. All actions require $G=1$. The unconditional cost is bounded by $bt+(1-b)qt\le 1/4+(1-b)r/2\le r(1-b)$. The mean is unchanged and
\begin{align*}
 \E_+(W-1)^2
 &\le (2/q)\E_+(L-1)^2+2(M-t)\delta_t/e\\
 &\le \frac{4(1-p)}{qp^2}+\frac{2(1-p)}{bp}\exp[-p(t-1)] .
\end{align*}
The second term in the first line is twice the second moment of the public correction. Using $p\exp[-p(t-1)]\le2/t$ gives a variance factor bounded by $1+4/q+4/(bt)$. Since $t\asymp\min\{1/b,\sqrt{r/b}\}$, this is $O(1\vee1/\sqrt{rb})$. Taking the better of this policy and \eqref{eq:roulette} when available gives the unbiased batch bound.

\subsection{Truncation without correction}
For $b\le1/2$ let $t=M\wedge\lceil\sqrt{nr}\rceil$, $q=1\wedge r/(2t)$. Conditional on $G=1$, draw $J\sim\mathrm{Bernoulli}(q)$ independently. If $J=1$, buy the first $t\wedge(M-1)$ positions. Use
\[
 W=1+(J/q)(\min(L,t)-1).
\]
The cost is at most $qt\le r/2$ in expectation. On a positive row the mean shortfall of $Z$ is $p\delta_t$. The conditional mean of $W$ is at most $1/p$, and $\Var_+ W\le q^{-1}\E_+(L-1)^2$. By total variance the row variance is at most $(1+2/q)(1-p)/p$. The bias vanishes at $p=1$. For $p<1$,
\[
 \frac{(p\delta_t)^2}{(1-p)/p}
 \le p(1-p)\exp[-2p(t-1)]\le 2/t .
\]
By Cauchy--Schwarz the squared total bias is at most $(2n/t)V$, and is zero for $t=M$. Thus the total error factor is $O(1+\sqrt{n/r})$, including $t=M$ because then $t\le \sqrt{nr}+1$. For $b>1/2$ the unbiased public procedure already has constant factor. Taking the better bound proves \eqref{eq:biased}.

\section{Sensitivity to a positive error floor}\label{app:slack}
The exact constant uses exactness on zero-variance pools. Here we relax the requirement to
\begin{equation}\label{eq:slack}
 \E(U-T)^2\le R V+\Delta,\qquad R,\Delta\ge0,
\end{equation}
where $\Delta$ is on the scale of a \emph{total}. On the prevalence scale the allowance is $\Delta/n^2$.

\begin{prop}\label{prop:slack}
Any unbiased adaptive procedure satisfying \eqref{eq:slack} and \eqref{eq:cost} obeys
\[
 \frac R{M-1}+\Delta\ \ge
 (M^{-1/2}-\sqrt\Delta)_+^2+
 \frac Mr\left[\frac1M-\sqrt{\frac\Delta M}(1+\sqrt{1+r})\right]_+^2.
\]
For precommitted procedures the following bounds hold with the same $H$ as in Theorem~\ref{th:oracle},
\[
 R+1+\Delta/n\gtrsim H\quad\text{under unbiasedness},\qquad
 R+1+\Delta/n\gtrsim 1\vee(H\wedge\sqrt{n/r})\quad\text{in general}.
\]
\end{prop}
\begin{proof}
In the proof with one defect, write $X_0=U_{\rm base}-n$ and $X=U_{\rm defect}-n$. On $D$ the alternative pool with the hidden label zero gives $\E[(X+1)^2\ind_D]\le\Delta$. Hence $\E[X^2\ind_D]\ge(M^{-1/2}-\sqrt\Delta)_+^2$ and $\E[X\ind_D]\le-1/M+\sqrt{\Delta/M}$. Off $D\cup F$, $X=X_0$ and $\E X_0=0$, so
\[
 |\E[X\ind_{(D\cup F)^c}]|=|\E[X_0\ind_{D\cup F}]|
 \le\sqrt{\Delta(1+r)/M}.
\]
Now use $\E X=0$ and Cauchy--Schwarz on $F$ with probability at most $r/M$. The displayed lower bound follows, including the case of zero probability. For the batch claims add $\Delta$ to the upper bound in \eqref{eq:cr} and $2\Delta/n$ to the right of \eqref{eq:biasedlower}. Multiplying as in Section~\ref{sec:oracle} proves the assertions since $x\le1$. For bounded $H'$ the additive one suffices.
\end{proof}
Thus a growing batch penalty is also visible without exactness at the oracle's zero set, for example when $\Delta=O(n)$ and the relevant penalty diverges. The proposition gives lower bounds with slack. It does not characterize the full tradeoff for arbitrary $\Delta$.

\end{document}